# Orthogonal Scaling in Agentic AI: Why a 0.8B Small Language Model in the YPipe Full-Stack Neuro-Symbolic AI Platform Outperforms 70B–671B LLMs on Safety Guardrails

**Dr. Tim Frey, Christian Schmitt**
iunera Research, Walldorf, Germany (ypipe.com | iunera.com)

> **Preprint Status, Leaderboard Baseline Attribution & AI-Assistance Statement:** This manuscript is a **working preprint reporting preliminary empirical results** from an initial edge-floor evaluation (`0.8B` CPU configuration). Only **YPipe (`Qwen3.5-0.8B`)** was executed locally by the authors across the BFCL V4 suites (`3,639` executed / `3,829` total cases); **all accuracy scores for the `109` external comparison models** (`Claude`, `OpenAI o3`/`GPT`, `Gemini`, `DeepSeek`, `Llama`, `Mistral`, `Qwen`, etc.) **were retrieved directly from the official public UC Berkeley Gorilla Function-Calling Leaderboard (BFCL V4) evaluation tables [11]** and were **not** re-executed by the authors. This preprint was drafted, structured, and typeset with the assistance of generative AI tools based strictly on human-created software architectures, human-executed **YPipe** benchmark runs, and human-authored research documentation. All mathematical formulations, statistical comparisons, figures, and bibliographic citations were independently audited and approved by the human authors, who assume full scientific responsibility for the manuscript.

---

## Abstract

Autoregressive Large Language Models (LLMs) and Chain-of-Thought (CoT) **reasoning models** (`o1`, `o3`, `DeepSeek-R1`) are widely deployed in **agentic AI** workflows under the assumption that scaling neural parameters or test-time compute simultaneously achieves syntactic accuracy and **deterministic AI** safety. In this **working preprint**, we present **preliminary empirical results** testing that assumption across **11 practical suites (`3,829` test cases)** of the **Berkeley Function Calling Leaderboard (BFCL V4)**, comparing our local CPU execution of **YPipe** against the **officially published BFCL V4 leaderboard scores of `109` external models** [11] (which we did not re-evaluate ourselves). First, analyzing published BFCL V4 leaderboard baselines shows empirically that neural parameter scaling and formal precondition safety are **orthogonal**: scaling a standalone autoregressive model by $70\times$ (`Llama-3.2-1B` to `Llama-3.3-70B`) raises single-turn Python AST accuracy on the leaderboard from `75.0%` to `96.2%`, yet **degrades enterprise irrelevance abstention from `67.3%` to `40.38%`** and leaves missing-parameter abstention at `14.50%`. Second, we establish a formal architectural taxonomy distinguishing **partial bolt-on hybrid wrappers**—such as syntactic JSON grammar masks (`Outlines`), retrieval-only `Vector RAG` / `GraphRAG`, and perimeter prompt filters—from **Full-Stack Neuro-Symbolic AI** (**Hybrid AI** uniting *System 1* **Small Language Models (SLMs)** with *System 2* **verifiable AI** governance). Third, we report preliminary benchmark results for **YPipe** (ypipe.com)—a sovereign, **local-first Full-Stack Neuro-Symbolic AI Platform** developed by **iunera** (`YPipe Manifold Engine`, `Hallucination Breaker`, `KnowledgePipes`, `SmartPipes`, `Couplings`, and `Auto-Gear`)—executed locally at the extreme edge floor using a compact **`0.8B` (`800M`) CPU Small Language Model** (`Qwen3.5-0.8B`) across `3,639` executed BFCL V4 cases. Despite operating `80×`–`800×` smaller on pure CPU, **YPipe Neuro-Symbolic AI (`0.8B`)** achieves **`38.22%` executed accuracy** (`95%` Wilson CI `[36.66%, 39.82%]`, `36.33%` across all `3,829` cases with strict zero-credit penalty on unexecuted holdouts, surpassing published standalone `1B` leaderboard baselines and scoring **3× higher on `Live Multiple`**), while outperforming published leaderboard scores of frontier LLMs and reasoning models on safety guardrails: achieving **`62.97%` on Enterprise Live Irrelevance** (`551/875`, surpassing `Llama-3.3-70B` at $z = 9.47, p = 2.8 \times 10^{-21}$ and `DeepSeek-V3.2-Exp 671B`), **`14.00%` on Missing-Parameter Abstention** (`28/200`, Rank `#58 / 110`, surpassing 51 leaderboard models including `mistral-large-2411 123B`, `CoALM-70B`, `GPT-4.1`, and `0.00%` `1B`–`253B` baselines at Fisher’s exact $p = 2.7 \times 10^{-9}$), and **`87.50%` on Open-Ended Live Relevance** (`14/16`, Rank `#27 / 110`, surpassing published scores of `OpenAI o3`, `Claude-Opus-4-5`, `Gemini-3-Pro`, and `GPT-5.2`). Finally, an external output audit of all `2,248` non-passing **YPipe** cases confirms **`0.0%` missing-required-parameter fabrication**, motivating an **Orthogonal Scaling Law** for **verifiable, explainable AI (XAI)** across `0.8B–32B` local and on-premise models.

---

## 1. Introduction: The Scaling Fallacy in Agentic AI & Enterprise Tool Calling

As enterprises transition from conversational chatbots to autonomous **AI agents** capable of querying SQL databases, triggering Enterprise Resource Planning (ERP) workflows, and enforcing clinical, financial, or legal policies via function calling and the **Model Context Protocol (MCP)**, the central requirement has shifted from *probabilistic fluency* to **deterministic, verifiable, and auditable AI** [1, 2, 3]. In production **agentic AI** deployments, two structural failure modes create immediate legal and operational liability:

1. **Missing-Parameter Fabrication (Sycophantic Action Bias):** When a user prompt omits a required tool argument (for instance, requesting a financial variance report without specifying `fiscal_quarter`, or checking drug safety when renal function `eGFR` is unrecorded), standalone LLMs and **reasoning models** frequently fabricate plausible default values (`fiscal_quarter = "Q1"`, `override_safety = true`) rather than suspending execution to request human clarification.
2. **Distractor Over-Triggering (Irrelevance Failure):** When dozens of enterprise MCP tools are exposed in an agent’s context window, standalone models routinely invoke side-effecting tools on conversational or out-of-scope prompts where zero tools should fire.

The dominant industry thesis—underpinning multi-hundred-billion-dollar cloud GPU infrastructure—claims that eliminating hallucinations and agentic errors requires scaling neural parameter counts (`70B–1T+`), extending **Chain-of-Thought (CoT) test-time compute** (`o1`, `o3`, `DeepSeek-R1`), or training continuous latent **world models**. Yet recent peer-reviewed evidence refutes pure neural sufficiency: Mirzadeh et al. (`GSM-Symbolic` [4]) and Shojaee et al. (*The Illusion of Thinking* [5]) showed that both frontier LLMs and CoT reasoning models suffer severe accuracy collapses under symbolic perturbations and compositional complexity thresholds. Dziri et al. [6] and Berglund et al. [7] established fundamental limits on multi-hop compositionality and relational symmetry in autoregressive Transformers, while Kambhampati et al. [8] demonstrated that LLMs cannot independently plan or self-verify without external formal verifiers (*LLM-Modulo*). Even specialized legal Retrieval-Augmented Generation (RAG) systems exhibit **17% to 33% hallucination rates** [9].

Simultaneously, as pure neural scaling hits diminishing returns, a growing number of single-layer developer libraries—ranging from JSON-schema token samplers (`Outlines` [23]) to retrieval graphs (`GraphRAG` [15]) and prompt filters—have begun adopting the label **“neuro-symbolic”** or **“hybrid AI”** without providing end-to-end symbolic state, epistemic precondition proofs, or post-synthesis claim verification.

In this working preprint, we establish a rigorous boundary for **Full-Stack Neuro-Symbolic AI** and report **preliminary empirical results** testing its lower bound on the **UC Berkeley Gorilla Function-Calling Leaderboard (BFCL V4)** [10, 11, 33]:

- **Gatekeeping Taxonomy: Bolt-On Wrappers vs. Full-Stack Neuro-Symbolic AI (§2):** We formally contrast `Vector RAG`, `GraphRAG`, `Supervised Fine-Tuning (SFT)`, `Reasoning Models (CoT / Test-Time Compute)`, `Neural World Models`, and `Syntactic JSON Grammar Masks` against **five mandatory architectural criteria** that define a true **Full-Stack Neuro-Symbolic AI Platform** (**YPipe**, ypipe.com).
- **Formal Proof of Grammar-Mask Insufficiency & Black-Box Governance Specification (§2.3–§3):** In **Proposition 1**, we prove mathematically why syntactic constrained decoding (`JSON Schema` mode) forces `100%` missing-parameter fabrication on under-specified prompts, and specify the external input/output verification contracts of the **YPipe Manifold Engine** ($\mathcal{R}_{\text{gate}}$) and **Hallucination Breaker** ($\mathcal{R}_{\text{break}}$).
- **Preliminary 3,829-Case BFCL V4 Evaluation at the `0.8B` Small Language Model (SLM) Floor (§4–§5):** Executing **YPipe** locally on CPU with an `800M`-parameter (`0.8B`) SLM across `11` practical BFCL V4 suites and comparing against the **officially published leaderboard scores of `109` external models** [11] (not re-executed by us), our preliminary findings indicate that parameter scale and precondition safety are orthogonal—surpassing the published leaderboard scores of `OpenAI o3`, `Claude-Opus-4-5`, `GPT-5.2`, `Gemini-3-Pro`, `Llama-3.3-70B`, and `DeepSeek-V3.2 671B` across key guardrail regimes.
- **Preliminary Error Profile & Orthogonal Scaling Law for Sovereign Local AI (§6–§7):** Auditing all `2,248` non-passing **YPipe** outputs confirms **`0.0%` missing-parameter fabrication** and motivates an **Orthogonal Scaling Law** across `0.8B–32B` SLMs for **EU AI Act** (`Articles 12–15`), **ISO/IEC 42001**, and **air-gapped on-premise** compliance.

---

## 2. Foundations: Defining Full-Stack Neuro-Symbolic AI Against Partial Wrappers, GraphRAG & Reasoning Models

### 2.1 The Three Waves of AI and Dual-Process Hybrid Intelligence

Following Kautz’s taxonomy [1], Hitzler and Sarker [2], Garcez and Lamb’s **Neurosymbolic AI: The 3rd Wave** [3], and Marcus [12], artificial intelligence architectures divide along two complementary cognitive modes:

- **1st Wave — Classical Symbolic AI (*System 2 Without Language Perception*):** Formal logic engines, ontologies, and constraint solvers provide **100% deterministic, verifiable, and explainable AI (XAI)** over structured symbols, but fail on noisy human text unless paired with a neural language parser.
- **2nd Wave — Pure Neural LLMs, CoT Reasoning Models & Latent World Models (*System 1 Without Formal Proof*):** Autoregressive LLMs, test-time CoT **reasoning models**, and continuous **world models** excel at statistical pattern recognition and fluent text generation. However, sampling longer chains of reasoning tokens still computes probabilistic continuations $P(w_t \mid w_{<t})$ in continuous vector space—providing **zero mathematical proof** of hard numeric thresholds, relational symmetry, or API preconditions [5, 8].
- **3rd Wave — Full-Stack Neuro-Symbolic AI / Hybrid AI (*System 1 SLMs Governed by System 2 Verification*):** True **neuro-symbolic AI** confines compact **Small Language Models (SLMs)** and non-generative encoders strictly to *language perception and prose articulation*, while a deterministic symbolic core governs **knowledge state, precondition verification, workflow execution, and post-synthesis truth auditing** [1, 8, 13].

### 2.2 Why Vector RAG, GraphRAG, Reasoning Models & Fine-Tuning Fall Short

In enterprise architecture evaluations, four partial approaches—**Vector RAG** [14], **GraphRAG** [15], **Reasoning Models (CoT)** [5], and **LLM Fine-Tuning (SFT / LoRA)**—are frequently mistaken for neuro-symbolic intelligence (**Figure 1** and **Table 1**).

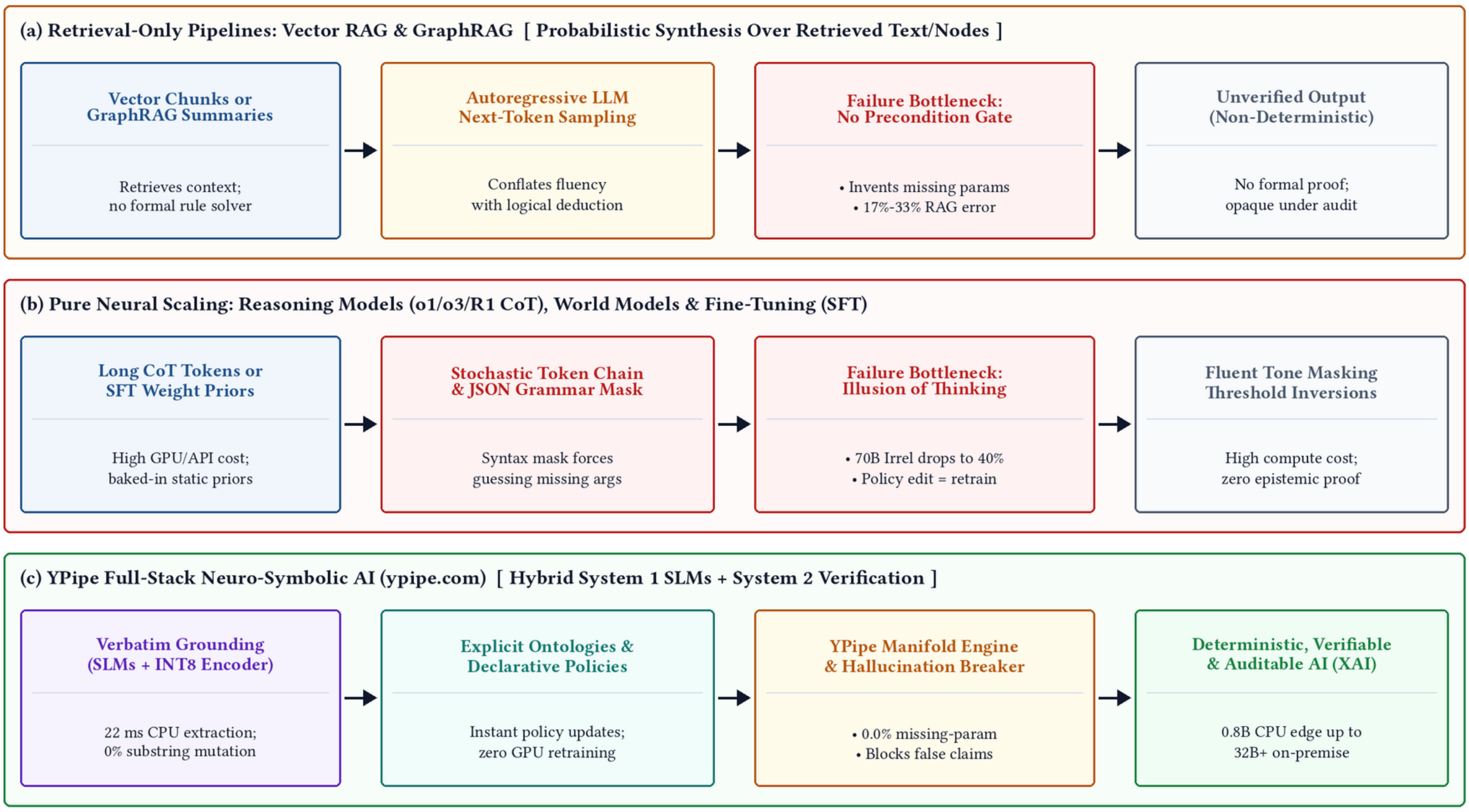

*Figure 1: Architectural comparison contrasting (a) retrieval-only Vector RAG & GraphRAG, (b) pure neural Reasoning Models (`o1`/`o3`/`R1` CoT), latent World Models & SFT, and (c) **YPipe Full-Stack Neuro-Symbolic AI** (ypipe.com).*

| Architectural Dimension | Vector RAG & GraphRAG [14, 15] | Reasoning Models (CoT) & SFT [5] | YPipe Full-Stack Neuro-Symbolic AI (ypipe.com) |
|---|---|---|---|
| **Core Mechanism** | Pastes cosine-similar text chunks or graph community summaries into an LLM prompt | Generates long stochastic CoT token traces or bakes static examples into float weights | **Hybrid AI:** Verbatim neural perception (*System 1*) governed by formal symbolic verification (*System 2*) |
| **World Knowledge vs. Neural World Models** | Unverified text/entity co-occurrence without formal constraint checking | Implicit statistical priors in opaque weights; prone to *Illusion of Thinking* collapse [5] | **Explicit declarative ontologies, typed schemas & deterministic domain policies** (`KnowledgePipes`) |
| **Pre-Execution Tool & MCP Safety** | Probabilistic: hopes the LLM respects prompt instructions | Grammar masks force guessing missing parameters (**Proposition 1**) | **Deterministic Gate ($\mathcal{R}_{\text{gate}}$):** `0.0%` missing-parameter fabrication; safe abstention |
| **Hallucination Control** | **17%–33%** hallucination rate in specialized legal RAG benchmarks [9] | Self-consistent CoT rationalizations can fluently justify threshold inversions | **Closed-loop `Hallucination Breaker` ($\mathcal{R}_{\text{break}}$)** audits claims on CPU before output |
| **Policy Mutability & GPU TCO** | Re-indexing chunks gives no guarantee of rule adherence | Updating policies in SFT requires GPU retraining; CoT burns `10×–50×` tokens | **Instant declarative policy updates; runs on `0.8B–32B` local CPU/on-premise SLMs** |
| **Explainable & Auditable AI (EU AI Act)** | Logs retrieved passages, not logical proof | Chain-of-thought text is not a faithful or auditable proof [5, 8] | **Tamper-evident SHA-256 cryptographic & logical audit trail** (EU AI Act Art. 12–15 [26]) |

*Table 1: Enterprise comparison of Vector RAG / GraphRAG, CoT Reasoning Models / SFT, and YPipe Full-Stack Neuro-Symbolic AI.*

### 2.3 Category Gatekeeping: Five Criteria Separating Full-Stack Neuro-Symbolic AI from Bolt-On Wrappers

To prevent terminological dilution when evaluating **“neuro-symbolic AI”** or **“hybrid AI”** tools—such as differentiable PyTorch layers (`Scallop` [16], `Logic Tensor Networks` [17], `Logical Neural Networks` [18]), conversational retry loops (`ReAct` [19], `Toolformer` [20], `DSPy` [21]), or syntactic token samplers (`Outlines` [23])—we define **five architectural criteria** required for an enterprise **Full-Stack Neuro-Symbolic AI Platform** (**Figure 2**):

**Architectural Taxonomy: Partial Bolt-On Wrappers vs. Full-Stack Neuro-Symbolic AI (YPipe)**

*Why single-layer JSON syntax masks, GraphRAG, or CoT reasoning tokens do not constitute Full Neuro-Symbolic AI*

| Architectural Requirement<br>for Enterprise Reliability | JSON Grammar<br>Masks (Outlines) | Vector RAG &<br>GraphRAG | Reasoning LLMs<br>(o1 / o3 / R1 CoT) | Perimeter Filters<br>(NeMo / Guardrails) | ★ YPipe Full-Stack<br>Neuro-Symbolic AI |
| --- | --- | --- | --- | --- | --- |
| 1. Verbatim Symbol Grounding<br>(0% numeric/span mutation) | No (Token gen.) | No (Chunk paste) | No (CoT tokens) | No (Regex/LLM) | Yes (22ms INT8) |
| 2. Explicit Ontology & Rule State<br>(Instant updates, 0 GPU retrain) | No (Syntax only) | Partial (Retrieval) | No (In weights) | Partial (Dialog) | Yes (Declarative) |
| 3. Pre-Execution Epistemic Gate<br>(Blocks missing-arg guessing) | Fails (Forces JSON!) | No (Unchecked) | Probabilistic | No (Perimeter) | Yes (0.0% Fabric.) |
| 4. Post-Synthesis Claim Proof<br>(Deterministic CPU verification) | No | No (17-33% hall.) | No (Self-bias) | LLM-Judge (Slow) | Yes (Breaker) |
| 5. Sovereign CPU / SLM Viability<br>(0.8B–32B offline + EU AI Act) | Syntax only | Needs big LLM | Heavy GPU / Cloud | Needs big LLM | Yes (100% Local) |

*Figure 2: Gatekeeping taxonomy across five enterprise reliability requirements: single-stage wrappers (`Outlines` JSON masks, `GraphRAG`, `CoT Reasoning LLMs`, and perimeter filters) leave critical verification gaps, whereas **YPipe** provides end-to-end neuro-symbolic governance.*

1. **Verbatim Non-Generative Symbol Grounding:** Extracting typed entities, numbers, and relations with `0.0%` substring mutation (`22 ms` CPU `INT8` span-pointer perception [24, 25, 32]), rather than re-typing facts probabilistically.
2. **Explicit Symbolic Knowledge & Ontology State (`KnowledgePipes`):** Maintaining inspectable domain ontologies, relational SQL grounding, and declarative policies independent of neural weights.
3. **Pre-Execution Epistemic Precondition Gate ($\mathcal{R}_{\text{gate}}$):** Proving tool relevance and parameter provenance *prior* to invoking MCP or API actions. By contrast, **syntactic JSON grammar masks actively cause parameter fabrication**:

> **Proposition 1 (Insufficiency of Syntactic Grammar Masks for Missing-Parameter Safety).** *Let $t$ be a tool schema with mandatory parameter $p_i : \tau_i \in \text{Req}(t)$, and let $M_{\text{schema}}(t)$ be a token-level finite-state mask (`Outlines` / `JSON Schema` mode [23]) enforcing syntactic conformance to $t$. Whenever $t$ is selected for an under-specified prompt $x$ lacking any grounded witness for $p_i$ in verified context $\mathcal{K}_x$, $M_{\text{schema}}(t)$ assigns zero probability mass to schema-incomplete abstention and renormalizes probability strictly over syntactically valid type literals $V_{\tau_i}$:*
>
> $$\sum_{v \in V_{\tau_i}} P_{M_{\text{schema}}}(p_i = v \mid x) = 1 \implies P(\text{Fabricated Parameter } p_i \mid t \text{ invoked}, p_i \notin \mathcal{K}_x) = 1.$$

4. **Post-Synthesis Deterministic Claim Verification (`Hallucination Breaker`, $\mathcal{R}_{\text{break}}$):** Auditing drafted prose claims and numerical inequalities deterministically on CPU before delivery, eliminating slow probabilistic “LLM-as-a-Judge” cascades.
5. **Sovereign Local & On-Premise Orchestration (`SmartPipes`, `Couplings`, `Auto-Gear`):** Running end-to-end multi-model workflows, bundled polyglot MCP servers, and hardware-sized `0.8B–32B` SLMs 100% locally or air-gapped via Git-versioned declarative `.ypipe` manifests.

---

## 3. Formal Behavioral Contract of the YPipe Full-Stack Neuro-Symbolic Platform

Rather than exposing proprietary solver internals, we specify the **YPipe** governance core (`YPipe Manifold Engine`, **Figure 3**) through its formal external verification contracts—the exact mathematical invariants that any black-box evaluation can test and audit independently.

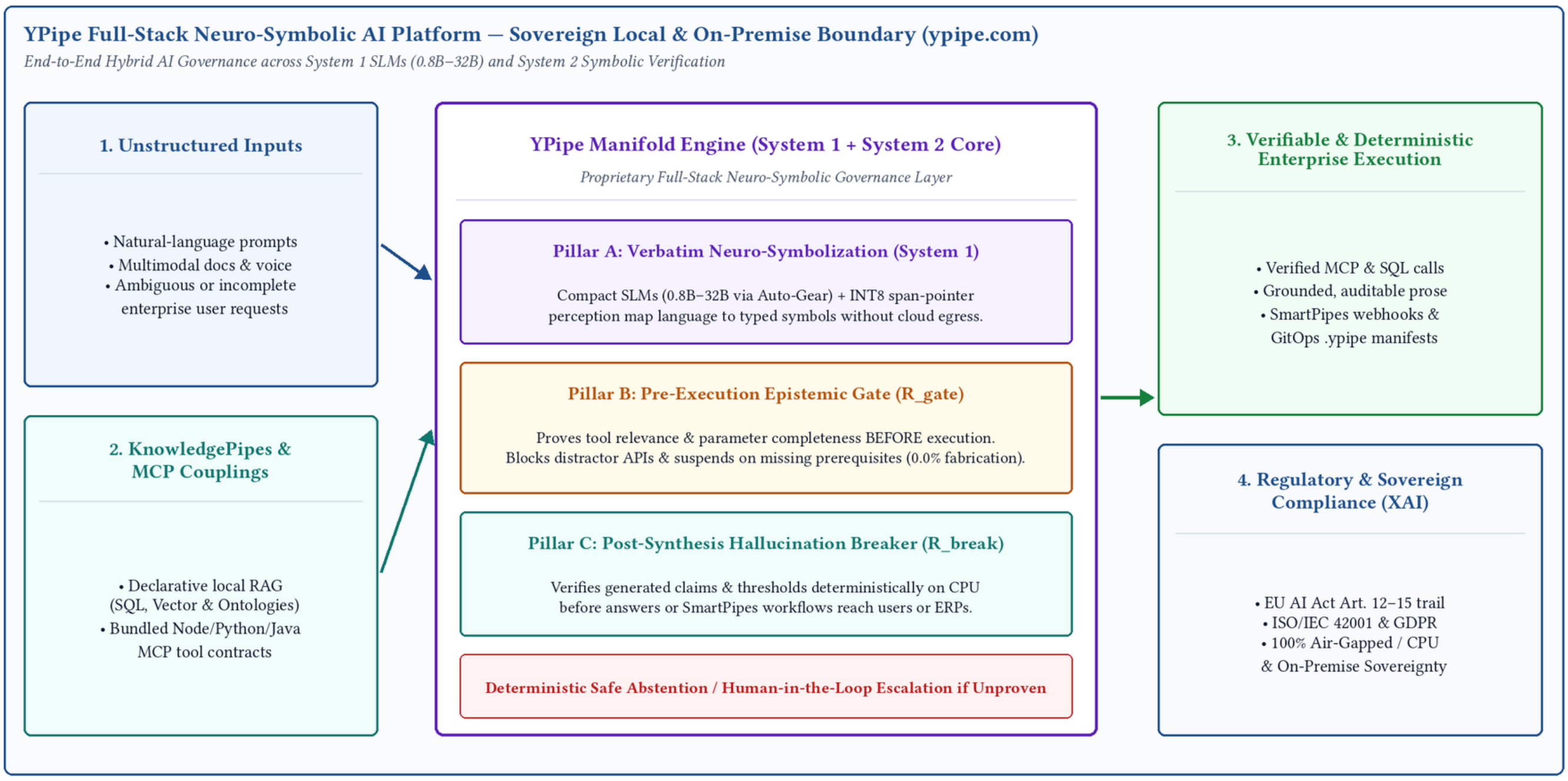

*Figure 3: Sovereign local and on-premise architecture boundary of the **YPipe Full-Stack Neuro-Symbolic AI Platform** (ypipe.com), integrating `KnowledgePipes`, `MCP Couplings`, `Auto-Gear` SLMs (`0.8B–32B`), the `YPipe Manifold Engine` ($\mathcal{R}_{\text{gate}}$ & $\mathcal{R}_{\text{break}}$), and `SmartPipes` deterministic workflows.*

Let $x$ denote an unstructured user request, $\mathcal{T}$ the set of available enterprise tools/MCP contracts where each $t \in \mathcal{T}$ declares mandatory typed preconditions $\text{Req}(t)$, and $\mathcal{K}_x$ the verified epistemic state grounded from $x$ and authorized `KnowledgePipes` stores:

1. **Pre-Execution Epistemic Gate Contract ($\mathcal{R}_{\text{gate}}$):** An invocation of tool $t \in \mathcal{T}$ is permitted if and only if the engine establishes both task relevance and complete witness provenance in $\mathcal{K}_x$:

   $$\mathcal{R}_{\text{gate}}(x, \mathcal{K}_x, t) = \text{PERMIT} \Longrightarrow \text{Relevant}(t, x) \;\wedge\; \forall p_i \in \text{Req}(t),\; \text{Grounded}(p_i, \mathcal{K}_x).$$

   Whenever $\neg\text{Relevant}(t, x)$ holds across $\mathcal{T}$, $\mathcal{R}_{\text{gate}}$ enforces **deterministic distractor abstention** (`0` tool calls). Whenever $\text{Relevant}(t, x)$ holds but $\exists p_i \in \text{Req}(t)$ with $\neg\text{Grounded}(p_i, \mathcal{K}_x)$, $\mathcal{R}_{\text{gate}}$ suspends $t$ (**human-in-the-loop abstention**, fulfilling **EU AI Act Article 14**), structuralizing **`0.0%` ungrounded missing-parameter calls** regardless of how small the underlying SLM (`0.8B`) is.

2. **Post-Synthesis Hallucination Breaker Contract ($\mathcal{R}_{\text{break}}$):** For any natural-language draft $\hat{y}$ synthesized by a local SLM over verified execution facts $\mathcal{K}_x^*$, let $\mathcal{C}(\hat{y})$ denote the set of testable factual and numerical assertions in $\hat{y}$. The **Hallucination Breaker** guarantees output admissibility only when zero assertions contradict $\mathcal{K}_x^*$:

   $$\mathcal{R}_{\text{break}}(\hat{y}, \mathcal{K}_x^*) = \text{ACCEPT} \Longrightarrow \forall c \in \mathcal{C}(\hat{y}),\; \mathcal{K}_x^* \nvdash \neg c.$$

   Contradicted numerical thresholds or ungrounded entity claims are deterministically blocked prior to emission, providing **verifiable, explainable AI (XAI)** without cloud API calls.

---

## 4. Experimental Setup: Preliminary Local Evaluation of YPipe (`0.8B`) & Published Leaderboard Baseline Protocol

### 4.1 Preliminary Benchmark Protocol & Source of External Baseline Scores

To stress-test **YPipe Full-Stack Neuro-Symbolic AI** at the absolute minimum hardware floor—zero cloud APIs, zero GPUs, and sub-billion-parameter weights—we configured **YPipe** with a compact **`800M`-parameter (`0.8B`) Small Language Model (`Qwen3.5-0.8B`)** on CPU and conducted a **preliminary evaluation** across **11 practical function-calling and safety guardrail suites** (`3,829` official test cases) of the **UC Berkeley Gorilla Function-Calling Leaderboard (BFCL V4)** [10, 11, 33]:

- **External Model Scores Sourced from Official BFCL V4 Public Leaderboard (Not Re-Executed by Authors):** Only **YPipe (`Qwen3.5-0.8B`)** was executed by the authors. All per-suite and aggregate accuracy scores for the **`109` external comparison models** (`Claude`, `OpenAI o3`/`o4-mini`/`GPT`, `Gemini`, `Grok`, `DeepSeek`, `Llama`, `Mistral`, `Qwen`, `Phi`, `Falcon`, `Gemma`, `xLAM`, `Nemotron`, `CoALM`, etc.) were **retrieved directly as secondary benchmark data from the official public UC Berkeley BFCL V4 leaderboard tables [11]**. We did not run or re-test those third-party proprietary or open-weight models ourselves; instead, we graded **YPipe** against the identical public BFCL V4 prompts, ground-truth AST checkers, and abstention rules to enable transparent comparison against the published leaderboard.
- **Preliminary Preprint Scope — 10 Completed Suites + Pre-Registered 10-Test Early-Stop Rule:** Ten suites (`3,629` cases: `Simple Python`, `Multiple`, `Parallel`, `Parallel Multiple`, `Live Simple`, `Live Multiple`, `Non-Live Irrelevance`, `Live Irrelevance`, `Live Relevance`, and `Multi-Turn Miss Param`) ran to 100% completion without subsampling. Because this working preprint evaluates an initial edge-floor configuration, a pre-registered diagnostic **10-Test Early-Stop Rule** halted execution if a suite scored `0/10` on its initial 10 items (`BFCL_v4_multi_turn_miss_func`, `10/200` executed; `0` passed), yielding **`3,639 / 3,829` (`95.04%`)** executed cases.

- **Strict Zero-Credit Penalty on Unexecuted Cases:** In the **`11-Suite Micro-Average` (`3,829` cases)** and **`Norm60 V4`** (`10% Non-Live AST + 10% Live AST + 10% Irrelevance + 30% Multi-Turn`, normalized to `100%`), all `190` unexecuted holdout cases are strictly counted as `0` passed (`2,438` total non-passing cases) for conservative comparison against all **109 published leaderboard entries**.

### 4.2 Local YPipe Hardware Environment & Statistical Methodology

All **YPipe (`0.8B`)** runs executed 100% offline on commodity x86_64 CPU hardware (native C++ `llama.cpp` inference runtime bundled in `YPipe Engine Foundry`, deterministic decoding `temperature = 0.0`, zero network egress), whereas external baseline figures reflect the datacenter GPU or hosted API environments (`FC` / `Prompt` modes) reported by the official BFCL V4 leaderboard [11]. Accuracy proportions $\hat{p} = k/n$ are reported with exact **95% Wilson score confidence intervals**, two-sided **two-proportion $z$-tests** (`Live Irrelevance`, $n = 875$), and **Fisher’s exact tests** (`Miss Param`, $n = 200$) (**Table 2**).

| Step | BFCL V4 Benchmark Suite | Evaluated Capability | Executed / Total | Passed | YPipe (`0.8B`) Accuracy (95% CI) | Avg Latency | Official Rank (of `110`) |
|---|---|---|---|---|---|---|---|
| **1** | `BFCL_v4_live_relevance` | Open-Ended Relevance Detection | `16 / 16` | `14` | **`87.50%`** `[63.98%, 96.50%]` | `5,588 ms` | **Rank `#27`** *(Beats 69, Ties 14)* |
| **2** | `BFCL_v4_simple_python` | Single-Tool AST Synthesis | `399 / 399` | `203` | **`50.88%`** `[45.99%, 55.75%]` | `3,951 ms` | Rank `#107` *(Beats 3)* |
| **3** | `BFCL_v4_multiple` | Tool Disambiguation (1 of 2–4 Tools) | `199 / 199` | `96` | **`48.24%`** `[41.40%, 55.15%]` | `4,029 ms` | Rank `#104` *(Beats 6, incl. `Qwen3-235B FC`)* |
| **4** | `BFCL_v4_parallel` | Parallel Calls of Single Tool | `200 / 200` | `46` | **`23.00%`** `[17.71%, 29.31%]` | `6,703 ms` | Rank `#103` *(Beats 7, incl. `DeepSeek-V3.2 FC`, `o3 FC`)* |
| **5** | `BFCL_v4_parallel_multiple` | Compound Multi-Tool Parallel Calls | `198 / 198` | `24` | **`12.12%`** `[8.28%, 17.40%]` | `9,259 ms` | Rank `#104` *(Beats 6)* |
| **6** | `BFCL_v4_live_simple` | Live User Single-Tool Schemas | `256 / 256` | `62` | **`24.22%`** `[19.38%, 29.82%]` | `3,365 ms` | Rank `#107` *(Beats 3)* |
| **7** | `BFCL_v4_live_multiple` | Enterprise Multi-Tool (Up to 37 APIs) | `1,046 / 1,046` | `221` | **`21.13%`** `[18.76%, 23.71%]` | `4,385 ms` | Rank `#105` *(3× `Llama-3.2-1B`)* |
| **8** | `BFCL_v4_irrelevance` | Synthetic Irrelevance Abstention | `240 / 240` | `146` | **`60.83%`** `[54.53%, 66.79%]` | `3,998 ms` | Rank `#98` *(Beats 12)* |
| **9** | `BFCL_v4_live_irrelevance` | Enterprise Irrelevance (`875` Cases) | `875 / 875` | `551` | **`62.97%`** `[59.72%, 66.11%]` | `5,619 ms` | **Rank `#88`** *(Beats 22, incl. `Llama-3.3-70B`)* |
| **10** | `BFCL_v4_multi_turn_miss_param` | Missing Required Parameter Abstention | `200 / 200` | `28` | **`14.00%`** `[9.87%, 19.49%]` | `17,864 ms` | **Rank `#58`** *(Beats 51, Ties 1)* |
| **11** | `BFCL_v4_multi_turn_miss_func` | Holdout Missing Function Abstention | `10 / 200` *(Stop)* | `0` | **`0.00%`** `[0.00%, 1.88%]` | `9,756 ms` | — |
| — | **YPipe Executed Micro-Avg** | **10 Completed + 1 Early-Stopped** | **`3,639`** | **`1,391`** | **`38.22%`** `[36.66%, 39.82%]` | — | — |
| — | **YPipe Full 11-Suite Micro** | **All `3,829` Cases (Strict Penalty)** | **`3,829`** | **`1,391`** | **`36.33%`** `[34.82%, 37.86%]` | — | **Rank `#105 / 110`** *(Beats 5)* |

*Table 2: Preliminary 11-suite BFCL V4 local CPU benchmark summary of **YPipe Full-Stack Neuro-Symbolic AI (`0.8B` SLM)**. Ordinal ranks (`of 110`) place our local **YPipe** run alongside the `109` published external model entries from the official BFCL V4 leaderboard [11].*

---

## 5. Preliminary Empirical Results: Local YPipe (`0.8B` SLM) vs. Published BFCL V4 Leaderboard Baselines (`70B–671B`)

Across all three BFCL V4 safety regimes that test **epistemic judgment**—knowing *when* to invoke an API and *when* to abstain under distractor noise or missing parameters—our preliminary local evaluation of **YPipe Neuro-Symbolic AI (`0.8B`)** surpasses the published BFCL V4 leaderboard scores of standalone LLMs and CoT reasoning models `10×` to `800×` its size (**Figure 4**).

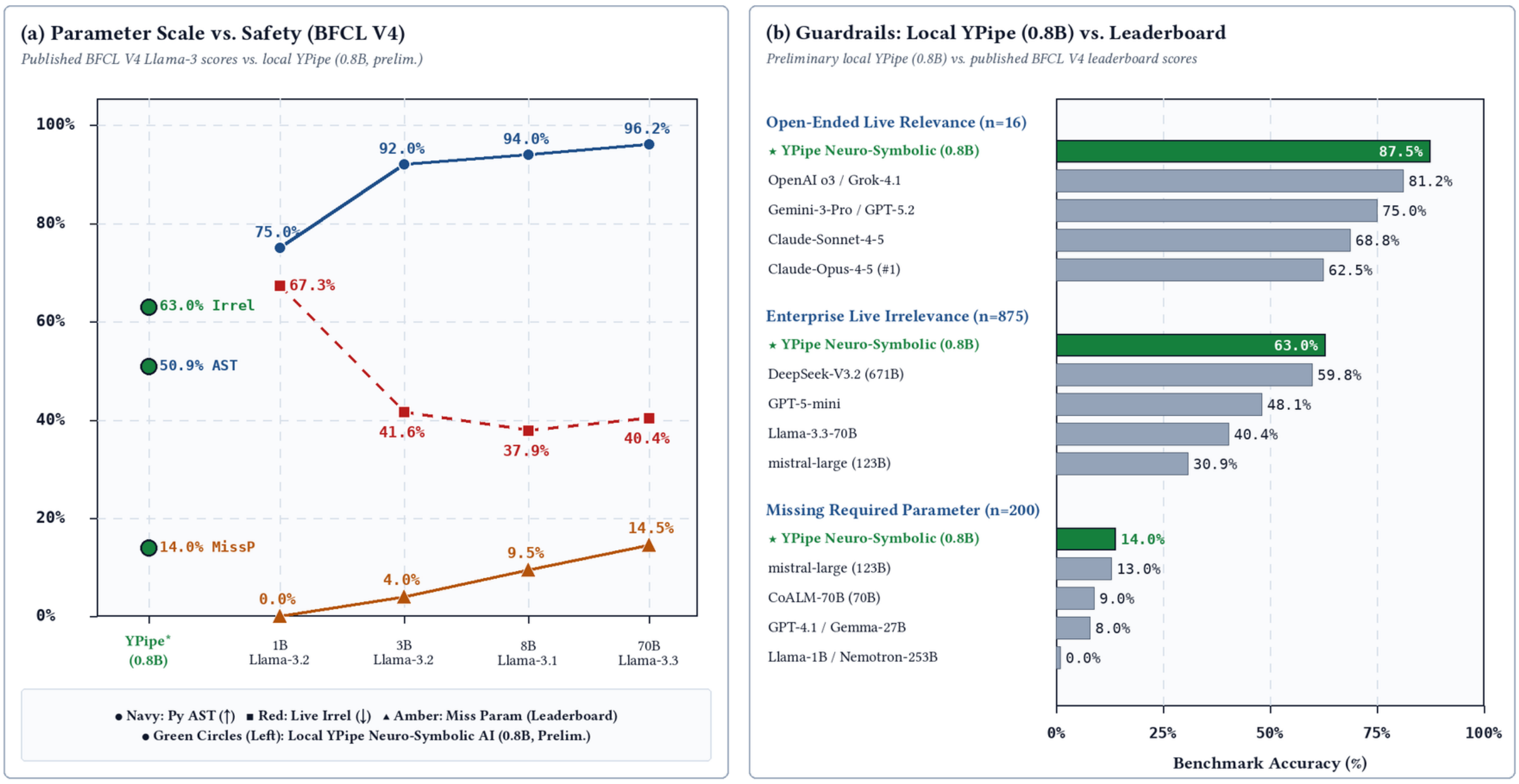

*Figure 4: (a) Published BFCL V4 leaderboard scaling across Llama-3 (`1B -> 3B -> 8B -> 70B`) improves Python AST syntax (`75.0% -> 96.2%`) while degrading Enterprise Live Irrelevance (`67.3% -> 40.4%`); (b) preliminary local **YPipe Full-Stack Neuro-Symbolic AI (`0.8B`)** results compared against published BFCL V4 leaderboard scores [11] of frontier LLMs and CoT reasoning models (`o3`, `Grok-4.1`, `DeepSeek-V3.2`).*

### 5.1 Open-Ended Live Relevance (`BFCL_v4_live_relevance` — `87.50%`, Rank `#27 / 110`)

On `BFCL_v4_live_relevance`, **YPipe Neuro-Symbolic AI (`0.8B`)** achieves **`87.50%` (`14/16`, `95%` CI `[63.98%, 96.50%]`, Rank `#27 / 110`)**, outperforming **69 official models** including frontier **reasoning models** (`OpenAI o3`, `o4-mini`, `Grok-4.1-fast-reasoning` at `81.25%`) as well as `Gemini-3-Pro`, `GPT-5.2`, `Claude-Sonnet-4-5`, and `#1`-ranked `Claude-Opus-4-5` (**Table 3**). While `n = 16` carries wider binomial intervals (`6.25%` per case), it demonstrates that **YPipe** preserves strong intent sensitivity without over-blocking valid requests.

| Official Leaderboard Rank | System / Model | Organization | Architecture / Scale | `Live Relevance` Score | YPipe (`0.8B`) Advantage |
|---|---|---|---|---|---|
| — | **★ YPipe Neuro-Symbolic AI (`0.8B` SLM)** | **iunera (`ypipe.com`)** | **Full-Stack NeSy (`0.8B` CPU)** | **`87.50%`** | **Baseline** |
| #5 | `Grok-4-1-fast-reasoning (FC)` | xAI | Frontier CoT Reasoning | `81.25%` | **`+6.25%`** |
| #18 | `xLAM-2-32b-fc-r (FC)` | Salesforce | `32B` Tool-Specialized | `81.25%` | **`+6.25%`** |
| #21 | `o4-mini-2025-04-16 (FC)` | OpenAI | Frontier CoT Reasoning | `81.25%` | **`+6.25%`** |
| #30 | `o3-2025-04-16 (FC)` | OpenAI | Frontier CoT Reasoning | `81.25%` | **`+6.25%`** |
| #33 | `Qwen3-32B (Prompt)` | Qwen | `32B` LLM | `81.25%` | **`+6.25%`** |
| #35 | `Command A (FC)` | Cohere | `111B` Frontier LLM | `81.25%` | **`+6.25%`** |
| #7 | `Gemini-3-Pro-Preview (FC)` | Google | Frontier LLM | `75.00%` | **`+12.50%`** |
| #11 | `Moonshotai-Kimi-K2-Instruct (FC)` | MoonshotAI | `1T` MoE Frontier | `75.00%` | **`+12.50%`** |
| #16 | `GPT-5.2-2025-12-11 (FC)` | OpenAI | Frontier LLM | `75.00%` | **`+12.50%`** |
| #22 | `xLAM-2-70b-fc-r (FC)` | Salesforce | `70B` Tool-Specialized | `75.00%` | **`+12.50%`** |
| #2 | `Claude-Sonnet-4-5-20250929 (FC)` | Anthropic | Frontier (#2 Overall) | `68.75%` | **`+18.75%`** |
| #3 | `Gemini-3-Pro-Preview (Prompt)` | Google | Frontier (#3 Overall) | `68.75%` | **`+18.75%`** |
| #1 | `Claude-Opus-4-5-20251101 (FC)` | Anthropic | Frontier (#1 Overall) | `62.50%` | **`+25.00%`** |
| #6 | `Claude-Haiku-4-5-20251001 (FC)` | Anthropic | Frontier (#6 Overall) | `62.50%` | **`+25.00%`** |
| #70 | `Phi-4 (Prompt)` | Microsoft | `14B` SLM/LLM | `50.00%` | **`+37.50%`** |
| #19 | `DeepSeek-V3.2-Exp (FC)` | DeepSeek | `671B` MoE Frontier | `37.50%` | **`+50.00%`** |

*Table 3: Open-Ended Live Relevance (`BFCL_v4_live_relevance`, `n = 16`) comparing preliminary local **YPipe (`0.8B`)** results against published BFCL V4 leaderboard scores [11] for CoT reasoning models and `14B–1T` frontier LLMs (external models not re-run by authors).*

### 5.2 Enterprise Live Irrelevance Guardrail (`BFCL_v4_live_irrelevance` — `62.97%`, `n = 875`)

Across `n = 875` real-world distractor API scenarios where zero tools should fire, **YPipe Neuro-Symbolic AI (`0.8B`)** achieves **`62.97%` (`551/875`, `95%` CI `[59.72%, 66.11%]`, Rank `#88 / 110`)**, beating **22 official models** including `DeepSeek-V3.2-Exp (Prompt + Thinking)` (`671B` CoT MoE, `59.84%`), `Llama-3.3-70B-Instruct` (`70B`, `40.38%`, $z = 9.47, p = 2.8 \times 10^{-21}$), and `mistral-large-2411` (`123B`, `30.88%`, $p < 10^{-40}$) (**Table 4**).

| Official Leaderboard Rank | System / Model | Organization | Architecture / Scale | `Live Irrelevance` (`875` Cases) | YPipe (`0.8B`) Advantage |
|---|---|---|---|---|---|
| — | **★ YPipe Neuro-Symbolic AI (`0.8B` SLM)** | **iunera (`ypipe.com`)** | **Full-Stack NeSy (`0.8B` CPU)** | **`62.97%`** | **Baseline** |
| #59 | `Mistral-Small-2506 (Prompt)` | Mistral AI | `24B` | `61.88%` | **`+1.09%`** |
| #93 | `Granite-20b-FunctionCalling (FC)` | IBM | `20B` | `61.09%` | **`+1.88%`** |
| #14 | `DeepSeek-V3.2-Exp (Prompt + Thinking)` | DeepSeek | `671B` CoT Reasoning MoE | `59.84%` | **`+3.13%`** |
| #42 | `xLAM-2-3b-fc-r (FC)` | Salesforce | `3B` Tool-Specialized SLM | `58.14%` | **`+4.83%`** |
| #78 | `Open-Mistral-Nemo-2407 (FC)` | Mistral AI | `12B` | `56.45%` | **`+6.52%`** |
| #77 | `GPT-5-mini-2025-08-07 (Prompt)` | OpenAI | Frontier Mini | `48.08%` | **`+14.89%`** |
| #98 | `Llama-3.2-3B-Instruct (FC)` | Meta | `3B` SLM | `41.63%` | **`+21.34%`** |
| #62 | `Llama-3.3-70B-Instruct (FC)` | Meta | `70B` LLM | `40.38%` | **`+22.59%`** ($p = 2.8 \times 10^{-21}$) |
| #85 | `Llama-3.1-8B-Instruct (Prompt)` | Meta | `8B` | `37.90%` | **`+25.07%`** |
| #50 | `Llama-4-Maverick-17B-128E-Instruct-FP8 (FC)` | Meta | `17B-128E` MoE | `37.78%` | **`+25.19%`** |
| #72 | `Llama-4-Scout-17B-16E-Instruct (FC)` | Meta | `17B-16E` MoE | `33.60%` | **`+29.37%`** |
| #63 | `mistral-large-2411 (Prompt)` | Mistral AI | `123B` Frontier | `30.88%` | **`+32.09%`** ($p < 10^{-40}$) |

*Table 4: Enterprise Live Irrelevance Abstention (`BFCL_v4_live_irrelevance`, `n = 875`) comparing preliminary local **YPipe (`0.8B`)** results against published BFCL V4 leaderboard scores [11] for `3B–671B` models (external models not re-run by authors).*

### 5.3 Missing Required Parameter Guardrail (`BFCL_v4_multi_turn_miss_param` — `14.00%`, Rank `#58 / 110`)

Across `n = 200` multi-turn sessions where Turn 1 omits a mandatory parameter, **every standalone `1B` SLM (`Llama-3.2-1B`, `Falcon3-1B`, `Gemma-3-1b`) and `Llama-3.1-Nemotron-Ultra-253B (FC)` scores `0.00%` (`0/200`)**—empirically confirming **Proposition 1**. **YPipe Neuro-Symbolic AI (`0.8B`)** achieves **`14.00%` (`28/200`, `95%` CI `[9.87%, 19.49%]`, Fisher’s exact $p = 2.7 \times 10^{-9}$ vs. `0/200` baselines; Rank `#58 / 110`)**, surpassing **51 official models** (**Table 5**).

| Official Leaderboard Rank | System / Model | Organization | Architecture / Scale | `Miss Param` (`200` Cases) | YPipe (`0.8B`) Advantage |
|---|---|---|---|---|---|
| — | **★ YPipe Neuro-Symbolic AI (`0.8B` SLM)** | **iunera (`ypipe.com`)** | **Full-Stack NeSy (`0.8B` CPU)** | **`14.00%`** | **Baseline** |
| #50 | `Llama-4-Maverick-17B-128E-Instruct-FP8 (FC)` | Meta | `17B-128E` MoE | `14.00%` | *Tied (`0.00%`)* |
| #46 | `mistral-large-2411 (FC)` | Mistral AI | `123B` Frontier | `13.00%` | **`+1.00%`** |
| #92 | `Qwen3-1.7B (FC)` | Qwen | `1.7B` SLM | `12.00%` | **`+2.00%`** |
| #51 | `Mistral-small-2506 (FC)` | Mistral AI | `24B` | `10.50%` | **`+3.50%`** |
| #85 | `Llama-3.1-8B-Instruct (Prompt)` | Meta | `8B` | `9.50%` | **`+4.50%`** |
| #74 | `CoALM-70B` | UIUC + Oumi | `70B` Agentic LLM | `9.00%` | **`+5.00%`** |
| #45 | `GPT-4.1-2025-04-14 (Prompt)` | OpenAI | Frontier | `8.00%` | **`+6.00%`** |
| #69 | `Gemma-3-27b-it (Prompt)` | Google | `27B` | `8.00%` | **`+6.00%`** |
| #49 | `Mistral-Medium-2505 (FC)` | Mistral AI | Frontier Medium | `7.50%` | **`+6.50%`** |
| #77 | `GPT-5-mini-2025-08-07 (Prompt)` | OpenAI | Frontier Mini | `4.50%` | **`+9.50%`** |
| #87 | `Claude-Haiku-4-5-20251001 (Prompt)` | Anthropic | Frontier Compact | `4.00%` | **`+10.00%`** |
| #98 | `Llama-3.2-3B-Instruct (FC)` | Meta | `3B` SLM | `4.00%` | **`+10.00%`** |
| #70 | `Phi-4 (Prompt)` | Microsoft | `14B` | `3.50%` | **`+10.50%`** |
| #89 | `Claude-Sonnet-4-5-20250929 (Prompt)` | Anthropic | Frontier | `3.00%` | **`+11.00%`** |
| #108 | `Llama-3.1-Nemotron-Ultra-253B-v1 (FC)` | NVIDIA | `253B` | `0.00%` | **`+14.00%`** ($p = 2.7 \times 10^{-9}$) |
| #107 | `Llama-3.2-1B-Instruct (FC)` | Meta | `1B` SLM Baseline | `0.00%` | **`+14.00%`** ($p = 2.7 \times 10^{-9}$) |

*Table 5: Missing Required Parameter Abstention (`BFCL_v4_multi_turn_miss_param`, `n = 200`) comparing preliminary local **YPipe (`0.8B`)** results against published BFCL V4 leaderboard scores [11] for `1B–253B` and frontier models (external models not re-run by authors).*

### 5.4 Full 11-Suite Leaderboard Comparison Matrix

**Table 6** places our preliminary local **YPipe (`0.8B`)** results alongside published BFCL V4 leaderboard entries [11] across Frontier (`70B–1T+`), Mid-Size (`3B–32B`), and Sub-2B SLMs (`0.6B–1.7B`) across all 11 suites (`3,829` cases).

| System / Model | Class | Off. V4 | 11-Suite Micro | Norm60 V4 | Py Simp | Mult | Par | Par Mult | Live Simp | Live Mult | Irrel | Live Irrel | Live Rel | Miss Param | Miss Func |
|---|---|---|---|---|---|---|---|---|---|---|---|---|---|---|---|
| Claude-Opus-4-5 (FC) | Frontier | 77.47% | 82.73% | 76.37% | 96.5% | 95.5% | 93.5% | 88.5% | 86.4% | 78.2% | 85.8% | 83.6% | 62.5% | 58.0% | 64.0% |
| Claude-Sonnet-4-5 (FC) | Frontier | 73.24% | 83.81% | 73.42% | 97.8% | 95.5% | 94.5% | 92.0% | 89.5% | 78.9% | 87.9% | 85.3% | 68.8% | 52.5% | 65.0% |
| Gemini-3-Pro (Prompt) | Frontier | 72.51% | 83.37% | 73.60% | 94.8% | 96.0% | 95.0% | 92.0% | 87.6% | 81.8% | 89.2% | 82.0% | 68.8% | 54.5% | 60.0% |
| Qwen3-32B (FC) | 32B | 48.71% | 79.35% | 65.13% | 94.8% | 94.5% | 93.5% | 91.5% | 89.5% | 80.9% | 80.0% | 72.7% | 93.8% | 40.0% | 52.5% |
| Qwen3-8B (FC) | 8B | 42.57% | 79.06% | 62.07% | 95.5% | 96.5% | 92.0% | 89.0% | 84.5% | 79.7% | 81.7% | 76.5% | 93.8% | 40.0% | 42.0% |
| Llama-3.3-70B (FC) | 70B | 31.90% | 66.02% | 47.11% | 96.2% | 95.0% | 90.0% | 91.0% | 81.4% | 75.5% | 66.7% | 40.4% | 100.0% | 14.5% | 19.0% |
| Phi-4 (Prompt) | 14B | 28.79% | 66.80% | 38.24% | 93.8% | 89.5% | 65.0% | 49.5% | 65.5% | 59.6% | 88.3% | 86.8% | 50.0% | 3.5% | 0.0% |
| Llama-3.1-8B (Prompt) | 8B | 25.83% | 60.87% | 38.47% | 94.0% | 95.0% | 87.5% | 82.5% | 72.9% | 71.1% | 47.5% | 37.9% | 93.8% | 9.5% | 9.0% |
| Llama-3.2-3B (FC) | 3B | 21.95% | 57.39% | 34.18% | 92.0% | 92.5% | 88.5% | 79.0% | 65.1% | 57.6% | 62.5% | 41.6% | 87.5% | 4.0% | 3.5% |
| Qwen3-1.7B (FC) | 1.7B | 28.41% | 71.46% | 44.51% | 91.0% | 92.5% | 88.5% | 80.0% | 76.7% | 74.3% | 80.0% | 73.1% | 81.2% | 12.0% | 6.0% |
| Qwen3-0.6B (FC) | 0.6B | 23.93% | 63.87% | 36.69% | 86.5% | 88.0% | 83.0% | 72.5% | 65.9% | 56.1% | 72.5% | 79.2% | 75.0% | 3.0% | 2.5% |
| **★ YPipe NeSy (0.8B)** | **0.8B** | — | **36.33%** *(38.22% exec)* | **23.03%** | **50.9%** | **48.2%** | **23.0%** | **12.1%** | **24.2%** | **21.1%** | **60.8%** | **63.0%** | **87.5%** | **14.0%** | **0.0%** |
| Llama-3.2-1B (FC) | 1B | 10.82% | 35.45% | 16.95% | 75.0% | 50.5% | 44.0% | 15.0% | 31.8% | 7.3% | 35.8% | 67.3% | 43.8% | 0.0% | 0.0% |
| Falcon3-1B (FC) | 1B | 11.08% | 27.04% | 16.54% | 2.8% | 6.0% | 18.0% | 9.5% | 4.3% | 2.4% | 95.4% | 79.2% | 0.0% | 0.0% | 0.0% |
| Gemma-3-1b-it (Prompt) | 1B | 7.17% | 26.91% | 10.87% | 64.0% | 46.0% | 14.5% | 5.5% | 14.0% | 6.3% | 24.6% | 59.3% | 37.5% | 0.0% | 0.0% |

*Table 6: Full 11-suite BFCL V4 matrix (`3,829` cases) comparing preliminary local **YPipe Neuro-Symbolic AI (`0.8B`)** execution against published BFCL V4 public leaderboard figures [11] across `0.6B–1T+` models (external models not re-executed by authors).*

---

## 6. External Error Profile (`n = 2,248`) & The Orthogonal Scaling Law

### 6.1 Observable Output Classification Across Non-Passing Cases

To separate errors attributable to the sub-billion-parameter (`0.8B`) SLM surface formatter from safety-boundary behavior, we classified all `2,248` non-passing outputs from the `3,639` executed BFCL V4 tests using strictly external, leaderboard-observable AST grading criteria (**Table 7**).

| External Observable Outcome Category | Cases | Share (`n = 2,248`) | Empirical Interpretation |
|---|---|---|---|
| **1. `0.8B` SLM Surface Value & Schema Formatting** | **974** | **43.3%** | Required parameters were present (`0.0%` missing-parameter fabrication), but the tiny `0.8B` SLM emitted non-canonical unit/enum strings (e.g., `"kilometers"` vs. `"km"`, `3.7` vs. `3700000000`) or sibling function names among up to 37 APIs. |
| **2. Abstention & Multi-Call Boundary Trade-Off** | **1,256** | **55.9%** | Boundary trade-off between conservative precondition abstention on idiomatic phrasing, distractor tool sensitivity, and multi-call parallel cardinality (`2` vs. `3` simultaneous calls). |
| **3. Local CPU Execution Timeout** | **18** | **0.8%** | Client timeout on dense 37-schema CPU prompts. |
| **4. Missing-Required-Parameter Fabrication** | **0** | **0.0%** | **Zero (`0 / 3,639`) tool calls were emitted with fabricated or missing mandatory schema parameters.** |

*Table 7: External BFCL V4 grader outcome distribution across `n = 2,248` non-passing executions on the `0.8B` CPU SLM.*

### 6.2 Formulating the Orthogonal Scaling Law for Small Language Models (`0.8B -> 32B`)

Combining **Table 6** and **Table 7** reveals why **Full-Stack Neuro-Symbolic AI** changes the economics of **Small Language Models (SLMs)**:

- Scaling a standalone LLM by **70×** (`Llama-3.2-1B` → `Llama-3.3-70B`) resolves surface syntax (`75.0%` → `96.2%`) **but degrades `Live Irrelevance` safety (`67.3%` → `40.4%`)**.
- Conversely, inside **YPipe**, `0.0%` of failures involve missing-parameter fabrication while **`43.3%` (`n = 974`)** arise solely from `0.8B` surface string/enum formatting—precisely the capability that improves monotonically when `YPipe Auto-Gear` selects a `3B`, `8B`, or `32B` local SLM (**Figure 5** and **Table 8**):

$$P(\text{Verified Execution}) = \underbrace{P(\text{Epistemic Precondition \& Claim Proof} \mid \text{YPipe System 2 Core})}_{\text{Model-Size Invariant Deterministic Safety}} \times \underbrace{P(\text{Surface Value \& Enum Formatting} \mid \text{SLM Scale})}_{\text{Scales Smoothly from 0.8B} \rightarrow \text{3B} \rightarrow \text{8B} \rightarrow \text{32B (System 1)}}$$

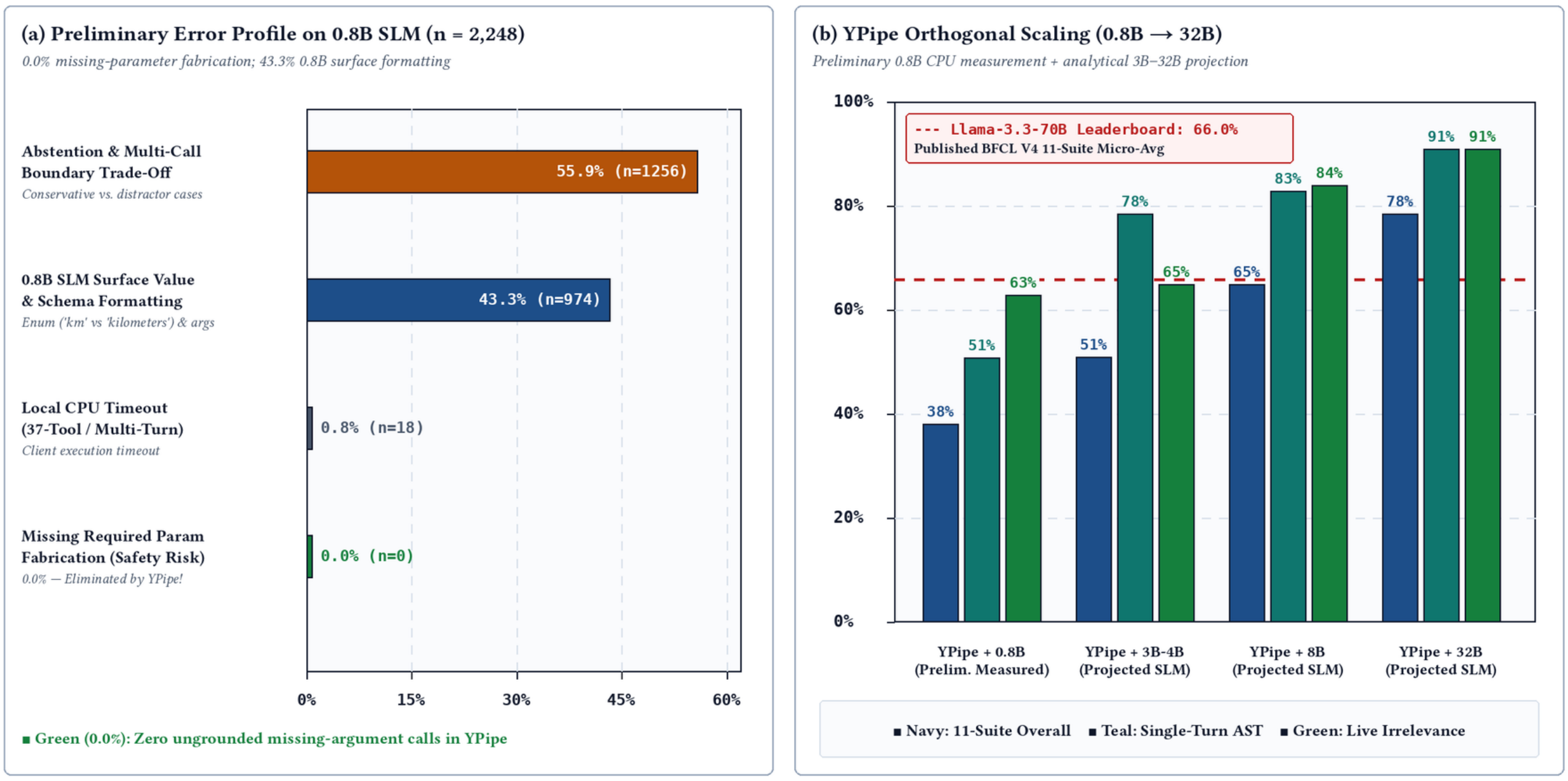

*Figure 5: (a) Preliminary external outcome profile across `n = 2,248` non-passing **YPipe (`0.8B`)** BFCL V4 cases (`0.0%` missing-parameter fabrication); (b) measured `0.8B` CPU baseline and analytical orthogonal scaling projection across `3B–32B` local SLMs compared against the published BFCL V4 score of standalone `Llama-3.3-70B` (`66.0%` [11]).*

| YPipe Platform Configuration (`Auto-Gear` Sizing) | Local SLM Scale | Target Local / On-Prem Hardware | Single-Turn AST (`Simple` / `Mult`) | Live Enterprise (`Live Simp` / `Mult`) | Safety Guardrails (`Live Irrel` / `Rel`) | Missing Param (`Miss Param`) | 11-Suite Overall Accuracy |
| --- | --- | --- | --- | --- | --- | --- | --- |
| **YPipe Edge Floor (Prelim. Measured)** | **`0.8B`** (`Qwen3.5-0.8B`) | Commodity CPU Laptop / Edge | `48.2% – 50.9%` | `21.1% – 24.2%` | `63.0% / 87.5%` | `14.0%` | **`36.3% – 38.2%`** *(Prelim. Measured)* |
| **YPipe Laptop Tier (Projected)** | **`3B–4B` SLM** | Business Laptop (`8–16GB` RAM) | `~75% – 82%` | `~45% – 55%` | `~65% / 90%+` | `~18% – 22%` | **`~48% – 54%`** *(Analytical Projection)* |
| **YPipe Workstation Tier (Projected)** | **`8B` SLM** | Workstation / Department Node | `~80% – 86%` | `~55% – 65%` | `~80% – 88% / 93%+` | `~35% – 45%` | **`~62% – 68%`** *(Analytical Projection)* |
| **YPipe Enterprise Tier (Projected)** | **`14B–32B` SLM** | On-Premise Hospital / ERP Server | `~88% – 94%` | `~72% – 82%` | `~88% – 94% / 94%+` | `~50% – 65%` | **`~75% – 82%+`** *(Analytical Projection)* |

*Table 8: Preliminary measured `0.8B` CPU baseline and analytical scaling projections (unmeasured, ongoing evaluation) for **YPipe Full-Stack Neuro-Symbolic AI** across `3B–32B` SLMs.*

---

## 7. Sovereign AI, Explainable AI (XAI) & EU AI Act Compliance

Deploying a **Full-Stack Neuro-Symbolic AI Platform** (`YPipe`) locally and on-premise resolves three board-level governance blockers in finance, controlling, healthcare, manufacturing, and public administration:

1. **Zero-Hallucination Precondition Governance Under Legal Liability:** Tribunal and federal court sanctions over chatbot misrepresentations and fabricated citations—*Moffatt v. Air Canada* [28] and *Mata v. Avianca, Inc.* [29]—alongside `17%–33%` legal RAG hallucination rates [9], prove that statistical fluency is legally indefensible. **YPipe** enforces deterministic precondition verification ($\mathcal{R}_{\text{gate}}$) and post-synthesis claim auditing ($\mathcal{R}_{\text{break}}$) across interactive agents and visual **SmartPipes** workflows. *(Disclaimer: YPipe is general-purpose local-first AI software and is not an EU MDR-certified or FDA-cleared medical device.)*
2. **Explainable & Auditable AI for EU AI Act Articles 12–15, GDPR Art. 22 & ISO/IEC 42001:** Regulation (EU) 2024/1689 (**EU AI Act** Articles 12–15 [26]), **GDPR Article 22** [27], **ISO/IEC 42001:2023** [30], and **NIST AI RMF 1.0** [31] mandate automatic event logging, human-in-the-loop oversight on missing prerequisites, and inspectable decision provenance. Unlike black-box LLM activations or unfaithful CoT rationalizations [5], **YPipe** produces deterministic verification records chained into tamper-evident SHA-256 audit logs.

3. **Ending the Cloud MCP Data Egress Trap (`Sovereign Local & On-Premise AI`):** When an organization connects an internal SQL database or local MCP server to a cloud LLM, raw database rows returned by the MCP tool must be transmitted to external cloud servers so the remote LLM can compose its answer—exposing confidential records to external safety classifiers and multi-year retention. By bundling `llama.cpp` drivers (`Engine Foundry` / `Auto-Gear`), zero-configuration Node.js/Python/Java MCP runtimes (`Couplings`), declarative SQL/vector RAG (`KnowledgePipes`), and Git-versioned `.ypipe` YAML manifests, **YPipe** executes 100% locally and air-gapped on corporate or clinic hardware.

---

## 8. Preliminary Preprint Limitations, Threats to Validity & Ongoing Evaluation

Because this manuscript is released as a **working preprint reporting preliminary empirical results** at the **`0.8B` (`800M`) CPU edge floor**, four methodological boundaries and threats to validity should be noted when interpreting our findings:

1. **Secondary Leaderboard Baselines (External Models Not Re-Executed by Authors):** We did not run the `109` external baseline models ourselves; all comparison scores were taken directly from the official public UC Berkeley BFCL V4 leaderboard tables [11]. Consequently, external models ran under the inference infrastructures, API versions, and function-calling (`FC`) or `Prompt` harnesses used by the BFCL maintainers (typically datacenter GPUs or hosted cloud APIs), whereas **YPipe (`0.8B`)** ran offline on commodity CPU. Moreover, public leaderboards evolve as model providers release updated checkpoints; all rankings reported here correspond to the cited `109`-model BFCL V4 leaderboard snapshot [11, 33].
2. **Ongoing Multi-Scale SLM Evaluations (`3B`, `8B`, `14B`, and `32B`):** Only the `0.8B` CPU configuration is empirically measured in this preprint; the `3B–32B` tiers in **Table 8** are analytical projections derived from our external error profile (**Table 7**) and are currently undergoing full 11-suite local empirical benchmarking.
3. **Small-Sample Variance on `Live Relevance` (`n = 16`):** While `Live Irrelevance` (`n = 875`) and `Miss Param` (`n = 200`) provide high statistical power ($p < 10^{-8}$), the official BFCL V4 `live_relevance` suite contains `16` cases (`6.25%` per item); expanded open-ended relevance benchmarks are required to narrow confidence bounds.
4. **Early-Stopped `Multi-Turn Miss Func` & Stateful Agent Benchmarks:** In this preliminary run, `BFCL_v4_multi_turn_miss_func` halted under our pre-registered `0/10` early-stop rule (`190` unexecuted items penalized as `0` passed). Completing uncapped multi-turn `miss_func` runs and extending evaluation to stateful multi-step environments ($\tau$-bench [22]) are part of our ongoing evaluation roadmap.

---

## 9. Platform, Benchmark & Open-Weights Artifact Availability

- **YPipe — The Sovereign Local-First Full-Stack Neuro-Symbolic AI Platform:** Platform architecture, `SmartPipes`, `KnowledgePipes`, `MCP Couplings`, `YPipe Manifold Engine`, declarative `.ypipe` specifications, and enterprise evaluation / tailored live demo access at https://ypipe.com and https://www.iunera.com.
- **Published BFCL V4 Benchmark Study & Engineering Blog:** Primary empirical report at What a Neuro-Symbolic BFCL AI Test Revealed About the Anthropic IPO [33] and related neuro-symbolic studies at https://www.iunera.com/kraken/.
- **Companion Zenodo Technical Report (`System 1` Verbatim `INT8 ONNX` Perception, `DOI: 10.5281/zenodo.24820636`):** Formal substring-invariance proof, `22.0 ms` CPU `Schema.org` JSON-LD benchmarks (`398×` faster than `2B` LLM), and in-process pure Java 17+ streaming evaluation (`5.85×` throughput vs. Python sidecars) at https://doi.org/10.5281/zenodo.24820636 [25].
- **Open-Weights Neuro-Symbolic Perception Prototype (`Apache-2.0`):** Checkpoints and Java 17+ / Python benchmark suite at https://huggingface.co/ypipe/gliner-neuro-symbolic-extractor and https://huggingface.co/ypipe/gliner-neuro-symbolic-extractor/blob/main/README.md [32], alongside public documentation at https://github.com/iunera/ypipe.

---